\documentclass{article}

 \usepackage[dblblindworkshop, final]{neurips_2026}
\workshoptitle{2nd Workshop on Agentic AI Benchmarks and Applications for Enterprise Tasks}
\usepackage[utf8]{inputenc} % allow utf-8 input
\usepackage[T1]{fontenc}    % use 8-bit T1 fonts
\usepackage{hyperref}       % hyperlinks
\usepackage{url}            % simple URL typesetting
\usepackage{booktabs}       % professional-quality tables
\usepackage{amsfonts}       % blackboard math symbols
\usepackage{nicefrac}       % compact symbols for 1/2, etc.
\usepackage{microtype}      % microtypography
\usepackage{xcolor}         % colors

\usepackage[utf8]{inputenc} % allow utf-8 input
\usepackage[T1]{fontenc}    % use 8-bit T1 fonts
\usepackage{hyperref}       % hyperlinks
\usepackage{url}            % simple URL typesetting
\usepackage{booktabs}       % professional-quality tables
\usepackage{amsfonts}       % blackboard math symbols
\usepackage{nicefrac}       % compact symbols for 1/2, etc.
\usepackage{microtype}      % microtypography
\usepackage{xcolor}         % colors
\usepackage{booktabs} 
\usepackage{graphicx}
\usepackage{enumitem}
\usepackage{microtype}
\usepackage{graphicx}
\usepackage{subcaption}
\usepackage{booktabs} 
\usepackage{tabularx}
\usepackage[para]{footmisc}
\usepackage{pifont}

\usepackage{multirow}
\title{From Manuals to Worlds: Synthesizing Executable Enterprise Environments for LLM Agents}

\usepackage[normalem]{ulem}  % normalem keeps \emph as italics
\newcommand{\del}[1]{}
\newcommand{\add}[1]{\textcolor{black}{#1}}

\author{%
\begin{tabular}{c c c c}
Harsh Vishwakarma\textsuperscript{*} &
K.N.~Ajay Shastry\textsuperscript{*} &
Pranoy Panda\textsuperscript{*} &
Vartika Sengar\textsuperscript{*} \\
Ankush Agarwal\textsuperscript{*} &
Suraj Nagaje\textsuperscript{*} &
Ganesh Senrayan\textsuperscript{*} &
Shrey Satapara\textsuperscript{*} \\
Sanika Wagh &
Pranav Bhagat &
Mohit Meena &
Ishan Jindal \\
Mahesh Chandran &
Satoshi Nakashima &
Hiromichi Kobashi
\end{tabular}
\\[5ex]
Fujitsu Research
}

\begin{document}

\maketitle
\begingroup
\renewcommand{\thefootnote}{*}
\footnotetext{Primary contributors.}
\endgroup
\newcommand{\name}{Enterprise Emulation System}

\begin{abstract}
Enterprise applications are often closed source, leaving their internal business logic and workings inaccessible. This creates a challenge for LLM-based agents which must learn how to interact with them to perform application-specific tasks. Learning directly on live enterprise applications however requires repeated interactions and trial-and-error that are generally restricted\del{ --- while knowledge learned from generic or open-source environments often fails to transfer to application-specific dynamics}\add{, while training on generic synthesized environments may not transfer to a specific application: in our experiments, such training raises Qwen3-8B's execution accuracy only from 0.31 to 0.34}. Fortunately, \del{substantial} information describing enterprise dynamics \add{often} already exists \del{, scattered across heterogeneous application artifacts such as user manuals, API documentation, and workflow specifications}\add{ in user manuals, which describe the application's \emph{workflows}, i.e., the ordered sequences of user actions required to complete a task (e.g., submitting and approving a leave request)}. The real challenge, then, is \del{reconstructing this fragmented information into coherent, structured, and executable environment knowledge}\add{converting these natural-language descriptions and app screenshots, spread across many pages, into a form that agents can both consult and interact with}.
To address this, we introduce \textbf{\name (EES)}, a framework that reconstructs enterprise dynamics from \del{heterogeneous artifacts}\add{user manuals} into a simulated replica of the actual environment. EES \del{leverages the available artifacts, transforming them into a System Functional Graph (SFG) and an Executable Environment (EE).}\add{produces two outputs: a \emph{System Functional Graph (SFG)}, which links each documented workflow to the API operations and data entities that realize it, and an \emph{executable environment}, a runnable application with a seeded database whose APIs are exposed as agent-callable tools.} We evaluate \del{this functionality}\add{EES} in a controlled setting on publicly documented EnterpriseArena applications, where EES has no access to the underlying implementations. \add{We measure \emph{execution accuracy}, the fraction of tasks an agent completes correctly, as judged against ground-truth trajectories.} Our results demonstrate that for Qwen3-8B~\citep{yang2025qwen3}, providing \add{the relevant parts of the} SFG \del{context yields a 10\% relative gain}\add{as context at inference time improves execution accuracy from 0.31 to 0.34 (10\% relative)}, while training on the EES executable environment followed by SFG-guided inference \del{improves performance by 52\% over the base model}\add{raises it to 0.47 (52\% increase over base)}.
\end{abstract}

\vspace{-0.2cm}
\section{Background and Introduction}
\vspace{-0.2cm}
Real-world enterprise applications require agents to complete multi-step workflows\add{, i.e., ordered sequences of actions that accomplish a task (e.g., submitting and approving a leave request),} that involve reasoning over application state, business constraints, access policies, and dependencies between operations. Operating in such environments requires agents to learn not only how to invoke tools, but also how actions interact with the application dynamics\add{, i.e., how each action changes the application's state and which subsequent actions it enables or blocks}. To support such functionalities, prior work has emphasized executable environments\add{, runnable applications with persistent state that agents interact with through tool calls,} for training and evaluating agents. These environments are either manually curated, as in CRMArena~\citep{huang-etal-2025-crmarena}, CRMArenaPro~\citep{huang-etal-2026-crmarena-pro}, EnterpriseBench~\citep{vishwakarma2025can}, EnterpriseArena~\citep{agarwal2026enterpriselab}, and EnterpriseOps-Gym~\citep{malay2026enterpriseops}, or generated at scale through environment-synthesis approaches such as EnvScaler~\citep{song2026envscaler} and Agent World Model~\citep{wang2026agent}.\\
While these environments provide valuable settings for learning general application interactions, the dynamics of a particular enterprise deployment may additionally depend on organization-specific business rules, roles, constraints, and workflow dependencies~\citep{gupta2026world, huang-etal-2026-crmarena-pro}. \add{\textbf{Example:}} Consider an agent trained on a generic HR application and subsequently deployed on a company's internal HR system. The agent may learn that processing a leave request involves submitting an application and obtaining approval, whereas the target system may additionally require checking the employee's leave policy, available balance, department-level approver configuration, or other intermediate conditions. \del{In such cases, the agent may understand the overall task while still lacking knowledge of how that task is realized within the target application.} Our analysis in Table~\ref{tab:main_results} shows that training \del{a Qwen 8B}\add{the Qwen3-8B}~\citep{yang2025qwen3} base model \del{using generally synthesised Agentic environments}\add{on environments synthesized for general-purpose applications by Agent World Model (AWM)}~\citep{wang2026agent} improves execution accuracy \add{(the fraction of tasks an agent completes correctly)} only modestly, from \del{31\% to 34\%}\add{0.31 to 0.34}, on enterprise tasks~\citep{agarwal2026enterpriselab}. This suggests that learning general application dynamics alone may not be sufficient to capture the business logic of a specific enterprise deployment. Acquiring the missing dynamics directly can be difficult because internal enterprise applications are often closed source, making their implementation and business logic largely inaccessible~\citep{marro2025llm}.\\
At the same time, this application-specific knowledge is \del{not entirely unavailable}\add{often partially available}. Organisations commonly document significant parts of their systems through user manuals, API documentation and other enterprise artefacts\add{; in this work, we focus on user manuals, which combine natural-language descriptions with application screenshots}. These \del{resources}\add{manuals} provide descriptions of available operations, constraints, dependencies, and expected workflows. This suggests two natural directions for adapting agents to a target app: \del{artefacts}\add{manuals} can be provided as additional context during execution, or they can be used to help construct an environment in which the agent can learn the target application's behaviour.\\
The first direction is attractive because it avoids modifying the model. Prior work has explored retrieval-based external memory \citep{hu2026beyond} to provide agents with information at task time. We therefore evaluate a \del{RAG}\add{retrieval-augmented generation (RAG)} baseline over the \del{available enterprise documents}\add{user manuals}, but observe little to no improvement across models. One explanation is that enterprise knowledge is distributed across multiple \del{artifacts}\add{pages and screenshots}, while successful execution depends on relationships among operations, constraints, actors, and state transitions that are not explicitly represented in individual retrieved passages. \del{The second direction is to learn these dynamics through interaction, which requires an executable environment reflecting the target application. However, repeated interaction with a live enterprise deployment is often constrained by access, safety, and operational cost}\add{The second direction, learning through interaction, needs an executable replica of the target application, since repeated interaction with a live deployment is constrained by access, safety, and cost}~\citep{song2026envscaler,wang2026agent,assima2026,whatfix2024mirror}. These observations motivate \textbf{\name (EES)}, a framework that transforms \del{heterogeneous enterprise artifacts}\add{user manuals} into structured environment dynamics and an executable emulation\add{, i.e., an executable environment that replicates the target application}. EES ingests user manuals\del{, API documentation, and workflow specifications} and organizes recovered workflows, constraints, API relationships, and state transitions into a \textit{System Functional Graph (SFG)}\add{, a directed graph that links each workflow's steps to the API operations and data entities that realize them}. The SFG provides structured task-time knowledge and also \del{supports generation of the corresponding API}\add{guides the validation of the generated API} interfaces\add{, which are exposed to agents as Model Context Protocol (MCP) tools,} as part of the executable environment.\\
Our contributions are twofold:
(1) \textbf{EES}, a framework that reconstructs application-specific enterprise dynamics from \del{heterogeneous documentation}\add{user manuals} into structured knowledge \add{(the SFG)} and an executable\del{, validated} emulation\add{, whose coverage of the documented functionality and runtime behavior are automatically checked and iteratively refined};
% (2) an empirical study of transfer to organization-specific enterprise applications\del{, showing that SFG context and EES-based training improve execution, with a 10\% relative gain for Qwen3-8B from SFG context and a 52\% gain for the EES-trained model with SFG guidance over the untrained, no-context base model}\add{ on EnterpriseArena, showing that for Qwen3-8B, SFG context improves execution accuracy from 0.31 to 0.34, and training in the EES environment combined with SFG context raises it to 0.47}
% ; and
% (3) a human evaluation of environment fidelity against \del{target applications}\add{the real Frappe-HR application}, showing that EES recovers \del{a substantial portion of workflows and functional dynamics described in the source artifacts}\add{24 of 27 (88.9\%) API operations documented in its user manual}.
(2) \del{an empirical study of transfer to organization-specific enterprise applications, showing that SFG context and EES-based training improve execution, with a 10\% relative gain for Qwen3-8B from SFG context and a 52\% gain for the EES-trained model with SFG guidance over the untrained, no-context base model; and (3) a human evaluation of environment fidelity against target applications, showing that EES recovers a substantial portion of workflows and functional dynamics described in the source artifacts}\add{experiments on EnterpriseArena showing that SFG context and EES-based training raise Qwen3-8B's execution accuracy from 0.31 to 0.47, and that EES recovers 24 of 27 (88.9\%) manual-documented API operations of the real Frappe-HR application}.
% \begin{nolinenumbers}
\begin{figure*}[htbp]
    \vspace{-0.2cm}
    \centering
    \includegraphics[width=0.76\textwidth]{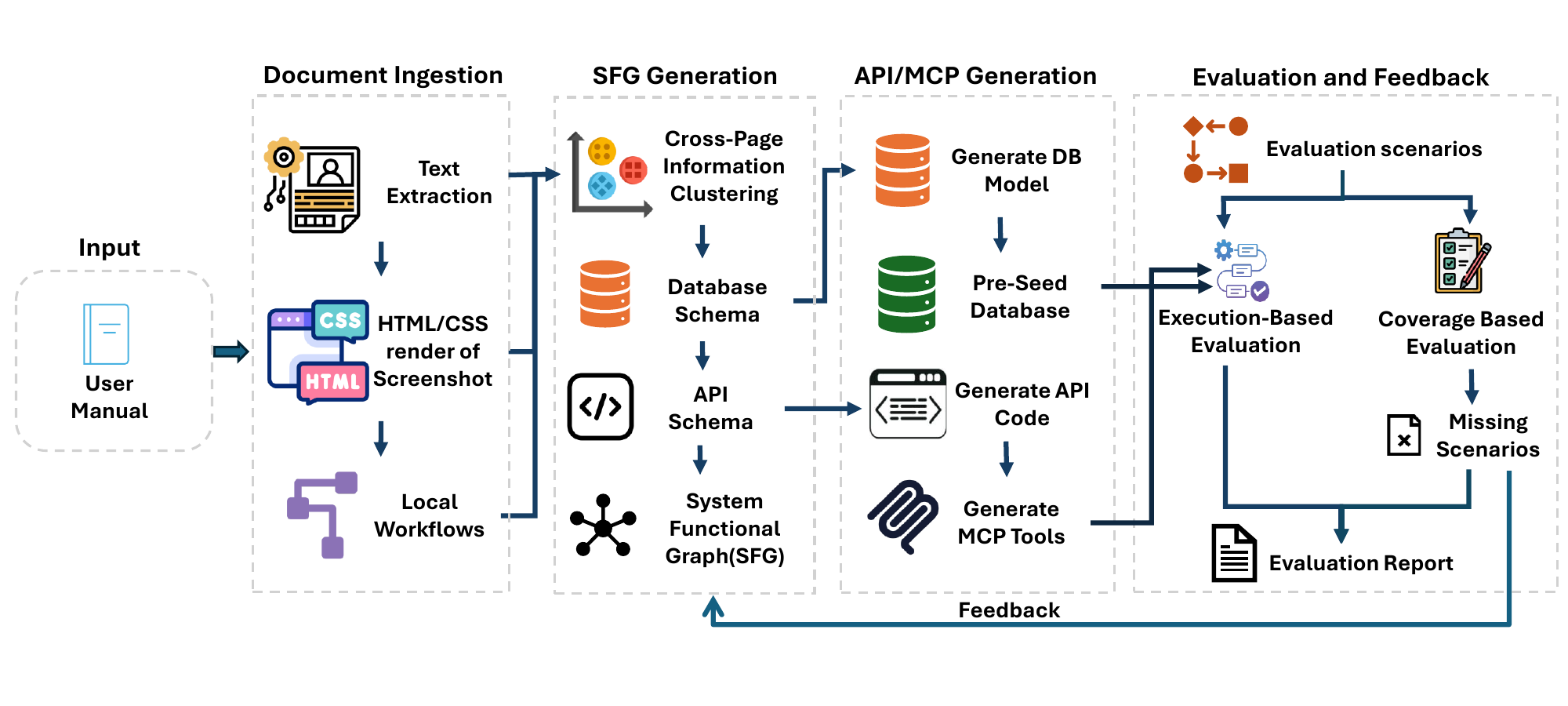}
    \vspace{-0.2cm}
    \caption[EmulationSystem]{\textbf{\name:} From manuals to executable worlds.}
    \label{fig:EES}
    \vspace{-0.2cm}
\end{figure*}
% \end{nolinenumbers}

\vspace{-0.2cm}
\section{Methodology}
\label{sec:methodology}
\vspace{-0.2cm}
\name \space reconstructs \del{enterprise}\add{application} dynamics in four stages: Document Ingestion, System Functional Graph (SFG) Construction, Executable Environment Generation, and \del{Evaluation}\add{Evaluation and Feedback}. The first two recover document-grounded workflows \add{(workflows traceable to the manual pages that describe them)} and organise them with corresponding API and database schemas into the SFG. \del{Evaluation checks coverage against the source documentation and feeds missing functionality back for refinement. The refined artifacts are compiled into an executable environment with seeded state and MCP tools, then validated through workflow-level execution tests.}\add{Before any code is generated, Evaluation and Feedback module checks whether these schemas and the SFG cover every \emph{functionality} described in the manual, where a functionality is a single operation the application must support (e.g., approving a leave request). Uncovered functionalities are fed back to SFG Construction for refinement. The refined schemas are then compiled into the executable environment: a database pre-populated with synthetic records (the \emph{seeded state}) and APIs exposed as MCP tools. Finally, Evaluation and Feedback module executes each SFG workflow against this environment to check that it runs correctly.}\\
\textbf{Document Ingestion}: \name \space takes \del{enterprise documents, such as user manuals or API documentation, containing text and screenshots}\add{a user manual containing natural-language text and application screenshots}. Each page is converted into a structured \del{intermediate} representation combining extracted text and parsed visual content. Screenshots containing tables, tabs, or application views are reconstructed as HTML to preserve information lost in plain-text extraction\add{. Unlike a textual description, HTML retains the screenshot's structure, such as table rows and columns, the selected tab, form fields, and which controls are enabled. This structure indicates what data the application stores and which actions are available on each screen}. From this representation, \name \space extracts \emph{local workflows}, \del{each capturing the ordered steps, actions, assumptions, and constraints of a procedure described on the page}\add{i.e., procedures as described on a single manual page, each recording its ordered steps, actions, assumptions, and constraints. Because manuals often split one procedure across several pages, a local workflow may be only part of a complete workflow}. \del{Workflows remain grounded to their source pages}\add{Each local workflow stores the identifier of its source page}, enabling subsequent stages to trace the recovered behaviour back to the original document.\\
\textbf{SFG Construction}: \add{This stage produces three outputs in two steps: it first derives a global database schema and API schema, and then builds the SFG by mapping workflows onto the API schema.} \name \space first combines related local workflows into \emph{global workflows} using semantic similarity between the workflows\add{, so that each global workflow represents one complete procedure}. Since every local workflow is grounded to the page from which it was extracted, grouping related workflows also groups their corresponding pages. We treat these workflow-specific page groups as \emph{cross-page-dependency-clusters} and use them to generate scoped database and API schemas\add{, i.e., schemas covering only the data and operations described in that cluster's pages}. The schemas generated across these cross-page dependency-clusters are then consolidated into a single global database schema and API schema. Next, \add{to build the SFG,} for each global workflow, \name \space maps every workflow step to the corresponding API calls from the global API schema and orders them according to the workflow. The \del{final} SFG is \del{constructed by consolidating}\add{the union of} all global workflows, their intermediate steps, and their mapped APIs \del{into}\add{as} a single directed graph, providing a unified representation of the workflows recovered across pages and documents and the APIs required for their execution. \del{Finally, the Evaluation step performs a schema-refinement loop where it checks whether the reconstructed SFG misses functionality described in the source documentation. When gaps are identified, this feedback is used to update the relevant schemas and regenerate the SFG while preserving previously recovered functionality. This feedback and regeneration process is repeated for a fixed number of iterations.}\add{The schemas and SFG are then refined using feedback from the Evaluation and Feedback stage, described below.}\\
\textbf{Executable Environment Generation}: Given the \del{SFG and generated}\add{refined} API and database schemas, \name \space constructs a runnable application in two stages. First, the schemas are converted into fixed Pydantic\footnote{\href{https://github.com/pydantic/pydantic}{Pydantic}}, SQLAlchemy\footnote{\href{https://github.com/sqlalchemy/sqlalchemy}{SQLAlchemy}}, and FastAPI\footnote{\href{https://github.com/fastapi}{FastAPI}} templates \add{(code skeletons)} defining database models and API structure, including fields, inputs, outputs, constraints, and relationships, while leaving API logic unimplemented. Second, \name \space generates the API logic with an LLM and populates the database with synthetic records following foreign-key dependencies to preserve consistency. The resulting APIs and database state undergo \del{contract, logic, and consistency checks}\add{three checks. \emph{Contract} tests verify that each API is correctly wired to create, read, update, or delete its database records. \emph{Logic} tests verify that each API produces the expected response and database changes on the seeded data. \emph{Consistency} checks verify that seeded records satisfy foreign-key and field constraints}, with failures triggering \del{bounded correction cycles}\add{LLM-based regeneration of the failing component, up to a fixed number of attempts}. Once validated, the APIs are exposed as FastMCP\footnote{\href{https://github.com/PrefectHQ/fastmcp}{FastMCP}} tools, yielding an executable environment with a known initial state \add{(the seeded database, which can be restored so that every run starts from identical data)} for agent interaction\add{.}\\
\textbf{\del{Evaluation}\add{Evaluation and Feedback}}: \name \space \del{evaluates}\add{validates} the reconstructed system at two levels: whether the SFG captures the functionality described in the source documents, and whether this functionality is correctly realized in the executable environment. At the first level\add{, performed before code generation}, inspired by~\cite{ferreira2025acceptance}, \name \space derives document-grounded \emph{user scenarios}\del{ representing atomic user actions or expected system behaviors}\add{. A user scenario is a short description, in the given/when/then format of acceptance testing, of what a user does and how the system should respond (e.g., \emph{given} an employee with remaining leave, \emph{when} they submit a request, \emph{then} it appears as pending for their approver). Each scenario is decomposed into the individual functionalities it requires}. These \del{scenarios}\add{functionalities} are checked against the API schema and SFG to determine whether \del{the documented operations are}\add{each is} covered by the reconstructed system. \del{Missing functionality is returned as feedback to the SFG Construction module, which updates the relevant API and database schemas and regenerates the SFG, forming the refinement loop described above.}\add{Uncovered functionalities are returned to SFG Construction as structured feedback: a list of missing API endpoints, each with its route, method, the functionality it should provide, and the manual pages that describe it. SFG Construction adds these endpoints, and any tables they require, to the affected schemas while preserving everything previously recovered, and then regenerates the SFG. We run this refinement loop for three iterations: an initial pass followed by two feedback rounds.} At the second level, once the executable environment is generated, \name \space \del{evaluates}\add{checks} whether the reconstructed functionality behaves correctly at runtime. Using the workflows and API sequences captured in the SFG, it generates integration tests \add{(tests that execute a whole workflow's API sequence rather than a single API)} that execute the corresponding MCP tools in order from the seeded application state, checking preconditions, expected API responses, postconditions, and database side effects. This identifies implementation-level failures, such as incorrect responses, authentication errors, or unexpected state changes, that cannot be detected from the SFG alone. Together, the two levels measure the functional coverage \add{(the fraction of required functionalities that are covered)} of the reconstructed SFG and the execution correctness of the generated environment. \textbf{Details of all modules are in Appendix~\ref{app:method}}\vspace{-0.2cm}
\section{Experimental Setup}
\vspace{-0.2cm}
We evaluate \name{} along two dimensions: (1) whether the reconstructed knowledge \add{(the SFG)} and executable environments improve agent task execution, and (2) how faithfully the generated environments reproduce the functionality of the target applications.\\
\textbf{Benchmark}: We use EnterpriseArena~\cite{agarwal2026enterpriselab}, which provides 500 enterprise-specific tasks over executable enterprise applications with publicly available \del{documentation}\add{user manuals}. This enables \name{} to reconstruct each application solely from its \del{documentation}\add{user manual}, while the independently implemented application serves as ground truth for evaluating reconstruction fidelity.\\
\textbf{Baselines and Context Conditions}: \del{We evaluate}\add{We compare five models, chosen to separate the benefit of training on an environment of the target application from the benefit of training in general:}
GPT-5.1\footnote{\href{https://developers.openai.com/api/docs/models/gpt-5.1}{GPT-5.1}}\add{, a strong proprietary model, as a reference};
Qwen3-8B\add{, the untrained base model};
Arctic-AWM-8B\footnote{\href{https://huggingface.co/Snowflake/Arctic-AWM-8B}{Arctic-AWM-8B}}~\cite{wang2026agent}\add{, Qwen3-8B trained on environments synthesized for general-purpose applications};
Qwen3-8B trained on EnterpriseBench (EB)~\cite{vishwakarma2025can}\add{, a manually built enterprise environment distinct from the target applications};
and Qwen3-8B trained on \name{}\add{-generated environments of the target applications}\del{ using Agentic GRPO}.
\add{Our two trained models (EB and \name{}) use Agentic GRPO, a variant of Group Relative Policy Optimization for multi-turn tool use. For each training task, the model generates a group of \emph{trajectories} (sequences of tool calls and the observations they return), each trajectory is scored by a reward [TODO: state the reward], and the model is updated toward trajectories that score above the group average.}
\del{These baselines compare \name{}-based training against the base model, training on general synthesized environments, and training on an alternative enterprise environment.} Each model is evaluated under \del{\emph{No Context}, \emph{+ Manual RAG}, and \emph{+ SFG RAG}}\add{three context conditions. Under \emph{No Context}, the agent receives only the task and the tool descriptions. Under \emph{+Manual RAG}, passages retrieved from the application's user manual are added to the prompt. Under \emph{+SFG RAG}, workflows and their mapped API sequences retrieved from the SFG are added instead}. Manual and SFG RAG use the same retriever and differ only in their knowledge source, isolating the effect of structured SFG knowledge from retrieval itself. Full baseline and retrieval details are provided in Appendix~\ref{app:implementation}.\\
\textbf{Evaluation Metrics}: We follow the two-phase MCPEval evaluation protocol~\cite{liu2025mcpeval} adopted by EnterpriseArena~\cite{agarwal2026enterpriselab}. We report Phase 2 \textit{Execution Accuracy}, \del{evaluating agent execution against ground-truth trajectories using}\add{the fraction of tasks that an LLM judge,} Claude-Sonnet-5%
\footnote{\href{https://docs.aws.amazon.com/bedrock/latest/userguide/model-card-anthropic-claude-sonnet-5.html}{Claude Sonnet 5}}%
\del{ as the LLM judge}\add{, marks as correctly completed by comparing the agent's trajectory with the ground-truth trajectory}. \\
% \add{[TODO: state briefly what Phase 1 measures and why only Phase 2 is reported.]}\\
\textbf{Implementation Details}: We construct EES environments for six documented EnterpriseArena applications:
Frappe HR\footnote{\href{https://docs.frappe.io/hr/introduction}{Frappe HR}},
Rocket.Chat\footnote{\href{https://developer.rocket.chat/apidocs}{Rocket.Chat}},
Zammad\footnote{\href{https://docs.zammad.org/en/latest/}{Zammad}},
Plane\footnote{\href{https://docs.plane.so/}{Plane}},
Dolibarr CRM\footnote{\href{https://wiki.dolibarr.org/index.php/User_documentation}{Dolibarr CRM}},
and GitLab\footnote{\href{https://docs.gitlab.com/user/}{GitLab}},
using GPT-5.1 \add{as the LLM in all EES stages}. EES has no access to EnterpriseArena implementations\del{, benchmark trajectories, or evaluation signals during construction}.
For training, we generate 1000 tasks each from EnterpriseBench, \name{}, and EnterpriseArena and train Qwen3-8B with Agentic GRPO \add{separately on each set. The EnterpriseArena-trained model trains on the target applications themselves and therefore serves as an upper-bound reference; it is reported in Appendix~\ref{app:training_EES}}.
For \name{}, \del{SFG workflows serve as task templates following}\add{each SFG workflow whose complete API sequence exists in the generated environment is used as a template and instantiated into concrete training tasks with the task-generation pipelines of}~\cite{vishwakarma2025can,agarwal2026enterpriselab}.
Full implementation details are provided in Appendix~\ref{app:implementation}.
\begin{table}[t]
\centering

% =========================================================
% Row 1: Main Results -- Full Width
% =========================================================
\begin{minipage}[t]{\textwidth}
\centering
\caption{Execution accuracy \add{on EnterpriseArena} across context conditions for base, proprietary, and trained models. \del{Manual RAG provides additional context, while SFG RAG provides structured environment knowledge.}\add{\emph{No}: no retrieved context; \emph{+Manual}: passages retrieved from the user manual; \emph{+SFG}: workflows and API sequences retrieved from the SFG. EB: EnterpriseBench.}}
\label{tab:main_results}
\small
\resizebox{\textwidth}{!}{%
\begin{tabular}{lccccc}
\toprule
\textbf{Context} &
\texttt{GPT-5.1} &
\texttt{Qwen3-8B} &
\texttt{Arctic-AWM-8B} &
\texttt{EB+Agentic GRPO-8B} &
\textbf{EES+Agentic GRPO-8B} \\
\midrule
No            & 0.61 & 0.31 & 0.34 & 0.37 & 0.39 \\
+Manual       & 0.61 & 0.30 & 0.36 & 0.36 & 0.38 \\
\textbf{+SFG} & \textbf{0.67} & \textbf{0.34} & \textbf{0.40}
              & \textbf{0.42} & \textbf{0.47} \\
\bottomrule

\end{tabular}%
}
\vspace{-0.5cm}
\end{minipage}
% =========================================================
% Row 2: Two Tables Side-by-Side
% =========================================================

\end{table}
\vspace{-0.2cm}
\section{Results and Analysis}
\vspace{-0.2cm}
\textbf{Performance Comparison against Baselines}: \del{Table~\ref{tab:main_results} highlights the motivating gap discussed in the Introduction.}\add{Table~\ref{tab:main_results} supports three findings.}
\add{\textit{(i) Training on an emulation of the target application transfers better than generic training.}} Under \emph{No Context}, base Qwen3-8B achieves 0.31 execution accuracy; training on general\add{-purpose} synthesised environments yields only a modest gain to 0.34 with Arctic-AWM-8B, while \del{enterprise-oriented training reaches}\add{training on enterprise environments reaches} 0.37 with EnterpriseBench and 0.39 with EES\add{, the only training source built from the target applications}. This suggests that generic environment training does not fully transfer to application-specific enterprise tasks.
\add{\textit{(ii) The user manual helps only once it is structured into the SFG.}} The \emph{+Manual} condition provides little or no improvement across models \add{(at most +0.02)}, indicating that relevant application knowledge is not readily usable in \del{raw, fragmented documentation}\add{its raw form, spread across manual pages and screenshots}. In contrast, \emph{+SFG} \del{consistently} improves performance \add{for every model}, reaching 0.67 for GPT-5.1, 0.34 for Qwen3-8B, 0.40 for Arctic-AWM-8B, 0.42 for EB+Agentic GRPO, and 0.47 for EES+Agentic GRPO. Since Manual RAG and SFG RAG use the same retrieval mechanism, \del{these gains isolate}\add{the difference between them reflects} the benefit of representing \del{documentation}\add{the manual} as structured application dynamics.
\add{\textit{(iii) The two outputs of EES are complementary.}} \del{EES therefore contributes through both outputs:} \add{For Qwen3-8B,} training \del{Qwen3-8B} in the reconstructed environment improves no-context accuracy from 0.31 to 0.39, while adding SFG context further raises it to 0.47 \add{(a 52\% relative gain over the base model)}, showing that EES provides both a target-grounded training environment and structured task-time knowledge. \add{The SFG also benefits models not trained with EES; for example, GPT-5.1 improves from 0.61 to 0.67.}\\
\textbf{Fidelity of the Emulated System}:
We evaluate how faithfully the EES-generated environment captures the functionality of the actual target application. For Frappe-HR, we construct a \del{human-verified}\add{manually verified} gold API set\del{ containing real-system operations grounded in the actual running application and compare}\add{: the 27 operations of the real, running Frappe-HR application that correspond to functionality described in its user manual. We compare} it against the APIs reconstructed by \name{}, allowing semantically equivalent one-to-one and many-to-one mappings\add{, i.e., a gold operation counts as recovered if one EES API, or several EES APIs together, perform the same function}. EES recovers 24 of \del{27 documented API intents}\add{these 27 operations} (88.9\%), although all matched operations exhibit partial parameter-level correspondence\add{: the operation exists, but some of its parameters are missing, extra, or named differently}, indicating that finer-grained API contracts remain a source of error. We further assess whether the automated \del{Module~4 evaluation}\add{coverage check of the Evaluation and Feedback stage (Section~\ref{sec:methodology})} is consistent with human assessment of reconstruction fidelity. As shown in \add{Appendix} Table~\ref{tab:feedback_coverage}, across three refinement \del{stages Module~4}\add{iterations, the feedback loop} improves Frappe-HR coverage from 88.5\% to 97.8\%\add{ (Dolibarr-CRM: 84.3\% to 94.7\%)}, reducing the gap between required and covered functionalities from 32 to 6. When we manually \del{verified}\add{inspected} the remaining 6 \del{missing}\add{uncovered} functionalities\add{,} 4 of them corresponded to the 3 \add{gold} APIs \del{from our previous mapping experiment}\add{that EES failed to recover in the mapping above (one missing API can underlie several functionalities)}. \textbf{More details in Appendix~\ref{app:add_res}.}

% The close agreement between \del{6 automatically generated missing functionality and 3 manually identified missing APIs}\add{the gaps found automatically and those found manually} indicates that \del{Module~4}\add{the automated coverage check} provides a reasonably consistent estimate of the reconstructed environment's fidelity to the actual application.

\vspace{-0.2cm}
% \section{Conclusion and Future Work}
\section{Conclusion}
\del{We presented \name{} (EES), a framework that reconstructs application dynamics from heterogeneous artifacts into a structured representation and executable simulation. Our results show that SFG-based environment context improves LLM-agent performance on EnterpriseArena, with further gains from training on the emulated environment.}\add{We presented \name{} (EES), which turns user manuals into an SFG and an executable emulation, improving Qwen3-8B's execution accuracy on EnterpriseArena from 0.31 to 0.47 when combined.}

% Future work will explore using EES for self-evolution, where agents continuously learn from interaction and feedback within the emulated environment to improve performance on the actual system.

\newpage
\bibliographystyle{plainnat}
\bibliography{custom}
% \section*{References}

% References follow the acknowledgments in the camera-ready paper. Use unnumbered first-level heading for
% the references. Any choice of citation style is acceptable as long as you are
% consistent. It is permissible to reduce the font size to \verb+small+ (9 point)
% when listing the references.
% Note that the Reference section does not count towards the page limit.
% \medskip

% {
% \small

% [1] Alexander, J.A.\ \& Mozer, M.C.\ (1995) Template-based algorithms for
% connectionist rule extraction. In G.\ Tesauro, D.S.\ Touretzky and T.K.\ Leen
% (eds.), {\it Advances in Neural Information Processing Systems 7},
% pp.\ 609--616. Cambridge, MA: MIT Press.

% [2] Bower, J.M.\ \& Beeman, D.\ (1995) {\it The Book of GENESIS: Exploring
%   Realistic Neural Models with the GEneral NEural SImulation System.}  New York:
% TELOS/Springer--Verlag.

% [3] Hasselmo, M.E., Schnell, E.\ \& Barkai, E.\ (1995) Dynamics of learning and
% recall at excitatory recurrent synapses and cholinergic modulation in rat
% hippocampal region CA3. {\it Journal of Neuroscience} {\bf 15}(7):5249-5262.
% }

%%%%%%%%%%%%%%%%%%%%%%%%%%%%%%%%%%%%%%%%%%%%%%%%%%%%%%%%%%%%
\newpage
\appendix

\section{Technical appendices and supplementary material}
\noindent This appendix provides supplementary material that supports the main paper. Due to space constraints, we defer implementation details, extended results,  and design choices to this section. Specifically, we include additional experimental results, notation reference, detailed reward formulations, extended related work, expert study protocols, MCP server tool specifications, licenses of all the open source models and services. The appendix is organized as follows:

\begin{enumerate}[nosep]
    \item \hyperref[app:limitations]{Limitations}
    \item \hyperref[app:future_work]{Future Work}
    \item \hyperref[app:method]{Detailed Methodology}
    \item \hyperref[app:add_res]{Additional Experiments, Results and Analysis}
    % \item \hyperref[app:reward]{Trajectory Reward Design}
    \item \hyperref[app:extended_related_work]{Extended Related Work}
    \item \hyperref[app:baselines]{Baselines and Context Conditions}
    \item \hyperref[app:implementation]{Implementation Details}
    % \item \hyperref[app:exp_study]{Expert Study Details}
    \item \hyperref[app:impact]{Impact Statement}
    \item \hyperref[app:licenses]{Licenses}
\end{enumerate}

% Future work will explore using EES for self-evolution, where agents continuously learn from interaction and feedback within the emulated environment to improve performance on the actual system.
\subsection{Limitations}
\label{app:limitations}
\begin{itemize}
    \item Currently dependent on strong LLM backbone, each respective modules requires strong base llm for reasoning and code generation tasks
    \item Dependency on only the available application artifacts, what is not present in documentation will not be captured.
    \item Since the pipeline is backed by an LLM, the implementation granularity might not match with the actual system, as number of APIs may differ, with different names and arguments. We focused on capturing the overall functionalities of the application.
    \item Currently, we don't support self refinement of the Emulated System based on the Human in the Loop
\end{itemize}

\subsection{Future Work}
\label{app:future_work}
Future work will explore using EES for self-evolution, where agents continuously learn from interaction and feedback within the emulated environment to improve performance on the actual system.

\subsection{Detailed Methodology}
\label{app:method}
\paragraph{Pipeline overview.}
The Enterprise Emulation System (\name{}) converts an application user-manual or API documentation PDF into three coupled forms of environment knowledge: (i) a page-grounded representation of the source documentation, (ii) structured database, API, and workflow specifications, and (iii) a runnable backend exposed through REST APIs and MCP tools. The implementation is divided into four sequential modules: Document Ingestion, System Functional Graph Construction, API Generation, and Evaluation. The complete pipeline proceeds as follows:
\begin{enumerate}
    \item \texttt{Document Ingestion(Module~1)} processes the input PDF once and produces a page-grounded extraction containing embedded text, reconstructed HTML of screenshot content, assumptions and constraints, and local workflows.
    \item \texttt{SFG Construction(Module~2)} generates a consolidate Database Schema, API Schema and a System Functional Graph using the extracted information from Module~1. 
    \item \texttt{Evaluation and Feedback(Module~4) - Phase~1}For refinement iteration $r=1,\ldots,R$, where $R$ is configured by \texttt{MAX\_RETRIES}, it constructs or updates the database schema, API schema, and System Functional Graph (SFG). The endpoint-validation portion of Module~4 then identifies document-grounded functionalities not represented by the current schemas. For $r>1$, the validator output from iteration $r-1$ is supplied to Module~2 through \texttt{Feedback}.
    \item After the final functional-refinement iteration, \texttt{API Generation(Module~3)} compiles the final schemas into a runnable APIs, SQL DB, and MCP-based application with seeded state.
    \item \texttt{Evaluation and Feedback(Module~4) - Phase~2)} performs complete execution-based evaluation by constructing executable workflows, resetting and starting the generated application, invoking its MCP tools, and checking responses and database side effects.
\end{enumerate}

\subsubsection{Document Ingestion - Module 1}
\label{app:document_ingestion}

Document Ingestion converts the input PDF into a structured, page-grounded representation that is treated as the evidence source by all later modules. 
The overall flow of the pipeline is 

\paragraph{Document intermediate representation.}
The intermediate representation is constructed using PyMuPDF by extracting the text layer and rendering each PDF page as an image. For every page, the extracted text, page render, embedded screenshots, and page identifier are retained and linked to their source page. Preserving both textual and visual modalities is important because the text layer captures directly extractable descriptions, while page renders and screenshots retain information conveyed through layout, UI state, selected tabs, tables, forms, and application interfaces that may not be recoverable from text alone.

\paragraph{Page-level semantic extraction.}
The semantic-extraction stage processes each page according to one of three routes:
\[
1. \texttt{page-wise  }   2. \texttt{screenshot-wise  }  3. \texttt{adjacent-sensitive}.
\]
The default route is \texttt{screenshot-wise}. Each route reuses the extraction operations of the preceding route and adds further context. 
For the \texttt{page-wise} route, a full-page extraction pass records complementary observations that are visually present but absent from the embedded PDF text. The \texttt{screenshot-wise} route additionally reconstructs individual embedded screenshots and performs a residual page-level pass that is explicitly instructed not to repeat information already represented by screenshot HTML. The \texttt{adjacent-sensitive} route adds a reconciliation pass that receives the neighboring page images and the current page's previously extracted content, and records only information needed to resolve cross-page continuity.
For every retained embedded screenshot, the system first reconstructs a self-contained HTML representation with inline CSS. This representation is intended to preserve visible interface structure rather than provide a textual summary. Visible labels, tables, tabs, selected controls, disabled controls, and checked states are retained. Text that cannot be read confidently is marked as uncertain rather than completed through inference.

Independent extraction passes additionally identify assumptions, preconditions, and constraints, and extract zero or more local workflows from each page. A local workflow contains a name and an ordered sequence of steps. Each step records its index, description, and supporting page evidence. The extraction prompts prohibit introducing hidden actions or user-interface details not visible in the source. Uncertain or inferred content must be identified explicitly, and non-English text is retained verbatim together with a bracketed translation.

\subsubsection{SFG Construction - Module 2}
\label{app:sfg_construction}

Module~2 transforms the page-grounded extraction into three coupled environment artifacts:
\begin{enumerate}
    \item a database schema describing persistent application state;
    \item an API schema describing operations over that state; and
    \item a System Functional Graph connecting documented workflows to the API and database surfaces that realize them.
\end{enumerate}

The construction pipeline consists of cross-page information clustering, Database and API schema synthesization, cross-schema validation, and workflow-to-API mapping.

\paragraph{Cross page dependency clustering.}
This stage first creates a persistent semantic index over local workflows and page summaries. All representations are embedded using \texttt{all-MiniLM-L6-v2} and stored in a persistent ChromaDB collection. Each local workflow is represented through an embedded workflow feature containing the workflow statement and its corresponding actions. Pairwise cosine similarity ($\geq 0.80$) is then computed across the local workflows. Workflows exceeding the configured similarity threshold are connected, and the resulting connected components are treated as candidate instances of the same global workflow. Their associated page evidence and step descriptions are then merged into a global representation.

This procedure resolves workflows fragmented across multiple pages and removes duplicate descriptions of the same behavior while preserving page-level lineage. Each global artifact retains mappings to the local pages and extracted evidence from which the workflow was constructed.

Each cluster contains its associated pages, relevant workflows, workflow-specific steps/actions, and a cluster summary. This limits each schema-generation call to a semantically coherent subset of the manual instead of presenting the entire document in a single generation call.

\paragraph{Database-schema synthesis.}
The database schema is generated by \texttt{ClusterSchemaBuilder} through four stages.

First, the builder independently generates a table-and-column skeleton for each page cluster. Tables and columns are inferred from the workflows and their corresponding steps. For every workflow step, the system also records the table and columns to which that step maps. Relationships are intentionally excluded from this first pass because an individual cluster may expose only one side of a cross-workflow relationship.

After all clusters have been processed, their database-schema skeletons are incrementally merged into a global schema. Tables and fields describing the same entity are deduplicated, and the workflow step-to-table mappings are remapped to the merged schema.

Using this global schema, relationship inference is decomposed over individual workflows rather than performed through a single global generation call. For each workflow, the LLM first identifies the relevant tables from the global schema and then infers the relationships among them. Foreign-key relationships for the extracted tables are determined by traversing the global workflows and the tables touched by their steps. Repeating this process across all workflows progressively maps the relationships while covering the available workflows and their steps.

For feedback and validation module support, when a previous schema is provided through \texttt{--old-db}, its tables and relationships are re-injected so that previously reconstructed functionality is not dropped. A dedicated preservation rule additionally ensures that a user table exists.

The merged schema is then checked using deterministic validation rules followed by an LLM correction loop. The validator detects inconsistent types, malformed relationships, missing referenced tables or columns, and other schema-contract violations. User tables are additionally required to expose an appropriate role field. The resulting schema therefore combines cluster-local evidence with workflow-level relationship resolution and global consistency checks.

\paragraph{API-schema synthesis.}
API generation follows an analogous cluster-first procedure. For each page cluster, \texttt{ClusterAPIBuilder} generates an endpoint skeleton using the cluster evidence, cluster summary, relevant global workflows, and the scoped database schema. If a previous API schema is provided through \texttt{--old-api}, all baseline endpoints are supplied to the cluster-generation stage and preserved even when a cluster-specific generation call fails or omits them.

The endpoint lists generated across clusters are then merged and deduplicated into a single global API surface. Standard user CRUD endpoints are guaranteed to exist. A separate contract-population call is subsequently performed for each endpoint to generate its query parameters, path parameters, request bodies, response fields, and status codes.

The completed API schema is then validated against the database schema. \texttt{APISchemaValidator} checks each endpoint's primary entity together with all query, body, and response fields against the database-column index. Invalid table references or field names trigger bounded correction attempts, with fuzzy table-name suggestions used where appropriate.

\paragraph{Cross-schema validation and unused-state detection.}
After the independent database and API builders complete, \texttt{Cross-Schema Validator} jointly reconciles the two artifacts. Deterministic corrections are applied first, followed by a bounded LLM-based correction loop for any unresolved inconsistencies. The pipeline then identifies ``zombie'' tables that are not referenced by any API endpoint. These tables are reported and can be removed according to the configured behavior. This stage produces the corrected schemas together with their validation results.

\paragraph{System Functional Graph(SFG) generation.}
The SFG is constructed after schema reconciliation. For every global workflow step, the system first narrows the candidate API set using entity and route overlap. An LLM then selects and orders the matching endpoints; when no LLM client is configured, a deterministic fallback is used. The resulting SFG contains:
\begin{itemize}
    \item workflow-to-API mappings and ordered workflow API chains;
    \item a directed API graph whose nodes are classified by CRUD operation and parent--child nesting; and
    \item an entity-to-API index.
\end{itemize}

Together with the endpoint contracts and database schema, these mappings represent how a documented user-facing workflow is translated into backend operations, which state entities are accessed, and which ordered operations are required to realize the workflow. The SFG therefore provides the structured workflow knowledge used both by the functional-refinement stage and by downstream workflow planning.

\subsubsection{Evaluation and Feedback -- Phase~1}
\label{app:phase1_refinement}

A single schema-generation pass can omit functionality when related requirements are distributed across pages or are expressed only through examples of user behavior. Phase~1 of Evaluation and Feedback Module therefore evaluates the database schema, API schema, and SFG before compiling them into executable code. It first derives document-grounded behavioral scenarios and then determines whether the current structured artifacts contain the functionality needed to realize each scenario.

\paragraph{Document partitioning and feature generation.}
The raw Module~1 extraction is partitioned into contiguous page ranges. The partitioner evaluates every pair of adjacent pages and predicts one of three boundary decisions: \texttt{CUT}, \texttt{NO\_CUT}, or \texttt{UNCERTAIN}. Low-confidence decisions receive a second review pass. The resulting boundaries are converted into page clusters and can optionally be assigned an LLM-generated label.

For each page cluster, the feature generator produces a Gherkin-style feature containing a user story and one or more scenarios~\citep{ferreira2025acceptance}. Every scenario is represented as an ordered sequence of \texttt{given}, \texttt{when}, and \texttt{then} steps and records the source pages from which it was derived. Reflection cycles allow the generator to revise an initially produced feature while retaining the same page-grounding requirement. A scenario is the atomic unit used for subsequent functionality and endpoint validation.

\paragraph{Functionality decomposition.}
For each scenario, the endpoint validator decomposes the intended behavior into atomic functionalities. Each functionality is assigned one of three provenance categories:
\begin{itemize}
    \item \texttt{documented}, when the behavior is explicitly stated in the source;
    \item \texttt{scenario\_implied}, when the behavior is required by the generated scenario but is not stated as a separate operation; or
    \item \texttt{system\_completeness}, when it represents supporting functionality introduced to make the reconstructed application operational.
\end{itemize}

This decomposition prevents a scenario-level verdict from concealing which individual operation, field, or state transition is absent.

\paragraph{Document-grounding verification.}
Evidence cards are constructed from the raw page text and reconstructed screenshot HTML. Each functionality is first retrieved against these cards using BM25. An LLM then examines the retrieved evidence and confirms or revises the functionality's provenance classification. This second grounding step distinguishes functionality actually supported by the source document from functionality introduced only by the generated scenario.

\paragraph{Schema and SFG coverage judgment.}
The validated functionalities are separately retrieved against cards derived from the API schema and SFG. BM25 identifies candidate endpoint and workflow matches, after which an LLM judge classifies each functionality as covered or uncovered. Uncovered functionalities are assigned the gap type \texttt{missing\_endpoint}.

The validator separates gaps into documented, scenario-implied, and system-completeness categories and records the available endpoints and matched workflows for the scenario. A scenario passes functional validation only when all verdict-affecting documented and scenario-implied functionalities are covered. The output contains one structured JSON or YAML record per scenario, together with aggregate summaries and a human-readable feedback report.

\paragraph{Feedback normalization.}
The implemented feedback loop consumes the literal \texttt{missing\_endpoints} field from each scenario record. This field is already the union of the validator's documented, implied, completeness, and entirely missing endpoint categories. Although the feedback normalizer includes support for incomplete-endpoint fields, the current validator does not populate such fields; consequently, the active refinement signal consists of missing endpoints.

All scenario-level validator files are concatenated and normalized into the single file. The normalizer derives route-and-method keys, removes duplicate missing-endpoint entries, and preserves the associated evidence and document-grounding explanations. Candidate additions are checked against the baseline database and API artifacts rather than being used to introduce unrelated entities without grounding.

\paragraph{Targeted regeneration.}
The database- and API-schema builders receive only the feedback associated with the pages and workflows represented by the current cluster. The next refinement iteration therefore extends the affected portions of the schema instead of regenerating all artifacts without localization.

Previous database tables, relationships, and API endpoints are supplied as baseline artifacts and are explicitly preserved. The global-resolution stage subsequently deduplicates the accumulated endpoint candidates. A feedback-signature hash is included in the checkpoint key: unchanged feedback permits checkpoint reuse, whereas a changed signature invalidates feedback-dependent artifacts and forces regeneration. Page information indexing artifacts are copied forward because they depend only on the source document.

This process is repeated for a fixed number of refinement iterations. At the end of Phase~1, the pipeline retains the final database schema, API schema, SFG, functional-coverage reports, and the evidence linking each reported gap to its source pages.

\subsubsection{Executable Environment Generation}
\label{app:executable_environment}

Module~3 compiles the refined database and API schemas into a runnable backend. The generated application uses Pydantic models for request and response validation, SQLAlchemy models for persistence, FastAPI for REST endpoints, SQLite for the default database backend, and FastMCP for agent-facing tools. PostgreSQL migration is optionally supported.

Generation is three staged: model and router generation, database pre-seeding, and API-logic generation.

\paragraph{Deterministic model and router generation.}
The input entity and API schemas are first structurally validated. Invalid entities and endpoints are recorded and filtered rather than causing the complete run to terminate. From the remaining schema, a deterministic template generator produces:
\begin{itemize}
    \item Pydantic entity models;
    \item SQLAlchemy ORM models and relationships;
    \item a FastAPI router with fixed endpoint signatures and routes; and
    \item authentication helpers.
\end{itemize}

The generator maps schema enums to Pydantic \texttt{Literal} types and converts supported validation rules into Pydantic field constraints and SQLAlchemy check constraints. An optional LLM hook can propose additional validation rules, but these additions are constrained by the existing schema.

\paragraph{Endpoint-logic generation.}
The generated router and ORM modules are parsed through Python's abstract syntax tree. For each endpoint, the implementation derives a separate logic-generation task. The LLM is permitted to fill in endpoint bodies but is not permitted to modify route paths, function signatures, model definitions, or endpoint contracts.

Each generated body is evaluated by two test layers. Deterministic contract tests check structural CRUD wiring, while generated logic tests check expected semantic behavior and database side effects against the seeded state. Failed tests trigger a bounded retry and reflection cycle for the corresponding endpoint. Progress is checkpointed at the endpoint level so that completed logic-generation calls do not need to be repeated after interruption.

When no LLM configuration is supplied, the deterministic application structure is still generated, but endpoint bodies remain explicit \texttt{NotImplementedError} skeletons. A fully executable environment therefore requires either generated endpoint logic or a separately supplied implementation. Test failures and unfixable entities or endpoints are accumulated in separate generation report; they are recorded non-fatally so that valid portions of the application can still be generated and evaluated.

\paragraph{Database pre-seeding.}
The database seeder transforms the verbose database schema into a semantic table description, topologically orders tables according to foreign-key dependencies, determines the number of rows to create for each table, and generates the corresponding records. Deterministic seeding is the default, while LLM-assisted row generation can be enabled.

Before insertion, deterministic repair and consistency passes check foreign-key integrity, self-referential ordering, and field validity. The accepted records are written both to the SQLite database and a backup \texttt{contract\_seed.json} file, which permits exact replay in later runs.

For tables designated as login tables, generated password fields are replaced by Bcrypt hashes of deterministic test passwords. The corresponding plaintext test credentials are stored for user authentication, which is further used by Evaluation and Feedback Module to authenticate against a known initial state.

\paragraph{MCP tool generation.}
After the router passes syntax validation, a deterministic generator creates \texttt{mcp\_server.py}. Each generated MCP tool wraps one REST endpoint and exposes its request parameters through the FastMCP interface. Refusing MCP generation when the router cannot be parsed prevents malformed generated Python from being exposed as an agent tool.

The principal generated application files are \texttt{models.py}, \texttt{db\_models.py}, \texttt{database.py}, \texttt{router.py}, \texttt{auth.py}, and \texttt{mcp\_server.py}, together with the populated \texttt{contract\_seed.db}, test artifacts, seed-data exports, credentials, and generation reports. When PostgreSQL is requested, a separate migrated application directory is created without altering the default SQLite artifact.

\subsubsection{Evaluation and Feedback -- Phase~2}
\label{app:phase2_refinement}

Phase~2 evaluates whether the structurally consistent schemas and generated endpoint implementations realize the documented workflows when executed against actual application state. This module creates executable workflow plans, starts the generated backend, invokes its MCP tools, and validates both observable responses and persistent database effects.

\paragraph{SFG-driven scenario construction.}
The module constructs deterministic scenarios directly from the SFG. For each scenario, it compares the APIs marked as covered with the API sequence defined for each SFG workflow. A scenario is generated only when all APIs required by the workflow are available. The resulting record includes an explicit \texttt{sfg\_workflow\_plan}, which preserves the required API execution order without additional planning.

This ensures that evaluation is not affected by workflows that depend on missing APIs.

\paragraph{Executable workflow generation.}
Each covered scenario is converted into a YAML workflow. The workflow generator supports four planning modes: \texttt{llm}, \texttt{sfg\_first}, \texttt{sfg\_only}, and \texttt{sfg\_api\_covered}. In SFG-based modes, the ordered API sequence is taken directly from the mapped workflow whenever the required APIs are available. LLM planning is used only according to the selected mode or as a configured fallback.

The generator selects an authentication strategy, constructs concrete MCP-tool inputs, and produces response and state assertions. The final plan is assembled deterministically after the tool arguments and assertions have been generated. Scenarios with only partial endpoint coverage produce a skipped workflow stub instead of being executed as though the required functionality existed.

\paragraph{Isolated workflow execution.}
Before each workflow is executed, the application database is restored from the seed state and fresh REST and MCP servers are started. The runner then resolves variables and secrets, applies the required authentication headers, and executes each workflow step through the corresponding MCP tool.

Resetting the environment before every workflow prevents state changes from one execution from affecting later tests. This is important for stateful enterprise workflows, where operations such as creation, update, approval, or deletion can change the validity of subsequent actions.

For each workflow step, the assertion engine can verify:
\begin{itemize}
\item the required preconditions;
\item the returned status and response payload;
\item the expected postconditions; and
\item direct SQL assertions on the application database.
\end{itemize}
Each run produces JSON, YAML, and Markdown reports containing the workflow status, step-level results, covered APIs, assertion outcomes, and failure or skip diagnostics.

\paragraph{Execution-level correction signals.}
The implementation uses two execution-grounded correction mechanisms. In Module~3, endpoint contract and logic tests trigger bounded regeneration of failing endpoint implementations. After the complete application is generated, Module~4 records structured diagnostics for workflow failures, incorrect responses, authentication errors, and database side-effect mismatches.

The automatic feedback sent to Module 2 is derived from the Phase 1 validator's \texttt{missing\_endpoints}. Phase 2 execution failures are retained as diagnostics for targeted correction of the SFG or generated implementation. Thus, automatic schema and API regeneration is driven by functional-coverage gaps, while full workflow execution validates the generated environment and provides evidence for further refinement.

\paragraph{Final fidelity report.}
The final stage combines the SFG, endpoint-validation results, SFG-driven scenario summary, and workflow-execution reports into two complementary views.

The endpoint-validation report summarizes the required, covered, and missing functionalities, unique API counts, and APIs observed during evaluation but absent from the generated schema. The workflow-execution report summarizes matched, executed, passed, failed, skipped, and unmatched workflows, together with per-API execution status and detailed failure diagnostics.

Together, these reports trace the evidence from source pages to documented functionalities, schema and SFG coverage, executable tool behavior, and database state changes. Workflows whose complete API sequences are available can also be used as executable task templates for downstream agent training and evaluation.

\subsection{Additional Experiments, Results and Analysis}
\label{app:add_res}

\begin{table}[]
    \centering
    \hfill
    % -------- Feedback Coverage --------
\begin{minipage}[t]{0.48\textwidth}
\centering
\caption{Document-grounded functionality coverage across feedback iterations.}
\label{tab:feedback_coverage}
\small

\resizebox{\textwidth}{!}{%
\begin{tabular}{llccc}
\toprule
\textbf{Application} &
\textbf{Refinement} &
\textbf{RFs} &
\textbf{CFs} &
\textbf{Coverage} \\
\midrule
\multirow{3}{*}{Frappe-HR}
& Initial       & 280 & 248 & 88.5\% \\
& + Feedback 1  & 280 & 266 & 95.0\% \\
& + Feedback 2  & 280 & 274 & 97.8\% \\
\midrule
\multirow{3}{*}{Dolibarr-CRM}
& Initial       & 115 & 97  & 84.3\% \\
& + Feedback 1  & 115 & 105 & 91.3\% \\
& + Feedback 2  & 115 & 109 & 94.7\% \\
\bottomrule
\end{tabular}%
}

\vspace{0.5mm}
{\scriptsize RFs = Required Functionalities; CFs = Covered Functionalities.}

\end{minipage}
\hfill
% -------- Reproducibility --------
\begin{minipage}[t]{0.48\textwidth}
\centering
\caption{Reproducibility of EES outputs across three independent runs. Values are reported as Mean $\pm$ Standard Deviation.}
\label{tab:reproducibility}
\small

\resizebox{\textwidth}{!}{%
\begin{tabular}{lccc}
\toprule
\textbf{App.} &
\textbf{APIs} &
\textbf{Tables} &
\textbf{WFs} \\
\midrule
Frappe-HR
    & $116.34 \pm 7.45$ & $37.34 \pm 4.95$ & $34.0 \pm 0.71$ \\
\midrule
Dolibarr-CRM
    & $82.0 \pm 4.24$ & $56.0 \pm 2.83$ & $28.34 \pm 0.71$ \\
\midrule
Rocket.Chat
    & $117.0 \pm 4.24$ & $138.34 \pm 9.19$ & $76.0 \pm 2.83$ \\
\midrule
Plane
    & $178.0 \pm 4.24$ & $56.0 \pm 1.41$ & $87.0 \pm 0.00$ \\
\bottomrule
\end{tabular}%
}

% \vspace{0.5mm}
% {\scriptsize Values are mean $\pm$ standard deviation.}

\end{minipage}

\end{table}
\subsubsection{Iterative Feedback Refinement:} Table~\ref{tab:feedback_coverage} demonstrates the effect of the feedback loop on recovering missing application functionality. Starting from the initial SFG reconstruction, each refinement iteration uses validation feedback to identify uncovered functionalities and selectively extend the database schema, API schema, and corresponding SFG mappings while preserving previously recovered behavior. As a result, functional coverage consistently increases across iterations for both Frappe-HR and Dolibarr-CRM, indicating that the feedback mechanism progressively improves the completeness of the reconstructed environment.\\
\subsubsection{Reproducibility of the Emulated System}: Table~\ref{tab:reproducibility} shows that, when the Document Ingestion output is fixed, independent EES runs converge to highly similar environment structures. Across applications, the number of workflows exhibits particularly low variation, while APIs and database tables show only modest deviations relative to their mean counts. This indicates that most stochasticity affects fine-grained schema realization rather than the overall functional structure of the emulated environment. The consistently small SDs across three runs therefore support the reproducibility of EES under a fixed document extraction input.\\
\subsubsection{Cost and Time Analysis}
\label{app:cost}

We estimate the time and monetary cost required to construct an emulated environment from a representative 50-page single-document manual, with the detailed breakdown reported in Table~\ref{tab:cost_time}. Document Ingestion (Module~1) requires approximately 30 minutes. SFG Construction and functional refinement (Module~2) require approximately 1--2 hours per iteration, while Evaluation (Module~4) requires approximately 0.5--1 hour per iteration. We perform three refinement iterations for both modules, resulting in approximately 3--6 hours for SFG construction and 1.5--3 hours for evaluation. Excluding executable environment generation (Module~3), the pipeline therefore requires approximately 5--9.5 hours per 50-page manual. \textbf{The latency majorly depends on the LLM provider and the max-tokens limit per minute}

We estimate monetary cost from the cumulative LLM token usage across all modules. For module $m$, the cost is computed as
\[
C_m =
\frac{T^{m}_{\mathrm{in}}}{10^6}P_{\mathrm{in}}
+
\frac{T^{m}_{\mathrm{out}}}{10^6}P_{\mathrm{out}},
\]
where $T^{m}_{\mathrm{in}}$ and $T^{m}_{\mathrm{out}}$ denote the total input and output tokens consumed by the module, and $P_{\mathrm{in}}$ and $P_{\mathrm{out}}$ are the corresponding API prices per million tokens. The total cost is computed as
\[
C_{\mathrm{EES}} = C_1 + 3C_2 + C_3 + 3C_4,
\]
where the factors of three account for the iterative SFG-construction and evaluation stages. Table~\ref{tab:cost_time} reports the corresponding runtime, token usage, and estimated API cost for each module.
\begin{table}[t]
\centering
\caption{Estimated time and LLM cost for generating an emulated environment from a representative 50-page manual. Modules~2 and~4 are executed for three refinement iterations.}
\label{tab:cost_time}
\small
\begin{tabular}{lccccc}
\toprule
\textbf{Module} &
\textbf{Iterations} &
\textbf{Time} &
\textbf{Input Tokens} &
\textbf{Output Tokens} &
\textbf{Cost (\$)} \\
\midrule
Document Ingestion       & 1 & 0.5 hr      & 0.05 M          & 0.02 M          & 0.26 \\
SFG Construction         & 3 & 3--6 hrs    & $\sim$10.5 M    & $\sim$4.6 M     & 59.13 \\
API/MCP Generation       & 1 & 0.5--1 hr   & $\sim$0.02 M    & $\sim$1.8 M     & 18.03 \\
Evaluation               & 3 & 1.5--3 hrs  & $\sim$3.6 M     & $\sim$3.2 M     & 36.50 \\
\midrule
\textbf{Total}           & -- & \textbf{5.5--10.5 hrs}
& \textbf{$\sim$14.17 M}
& \textbf{$\sim$9.62 M}
& \textbf{$\sim$113.92} \\
\bottomrule
\end{tabular}
\end{table}
\begin{table}
\centering
\small
\begin{tabular}{l|cc}
\toprule
\textbf{Model} & \textbf{Input} & \textbf{Output} \\
& \textbf{(\$ per 1M tokens)} & \textbf{(\$ per 1M tokens)} \\
\midrule
GPT-5.1 & 1.25 & 10.00 \\
Claude-5-Sonnet & 3.30 & 16.50 \\
\bottomrule
\end{tabular}
\caption{Inference costs via AzureAI for 5.1, and AWS Bedrock for Claude-5-Sonnet.}
\label{tab:cost_appendix}
\end{table}

\subsubsection{Training on EnterpriseArena vs. EES}
\label{app:training_EES}

To evaluate whether environments generated by EES can serve as proxies for training on the target system, we train Qwen3-8B separately on EnterpriseArena and the corresponding EES-generated environments. For both settings, we generate 1,000 training tasks using the task-generation pipeline proposed in~\citep{agarwal2026enterpriselab}. Training on EnterpriseArena improves execution accuracy from 31\% to 43\%, while training on EES reaches 39\%, recovering 66.7\% of the performance gain obtained from training directly on EnterpriseArena. This suggests that the reconstructed executable environments capture a substantial portion of the dynamics useful for agent training.
\begin{table}[t]
\centering

\begin{minipage}[t]{0.47\textwidth}
\centering
\caption{Documentation size across evaluated applications.}
\label{tab:application_pages}
\small
\begin{tabular}{lc}
\toprule
\textbf{Application} & \textbf{Pages} \\
\midrule
Frappe-HR      & 77  \\
Dolibarr-CRM   & 34  \\
Zammad         & 43  \\
Plane          & 150 \\
GitLab         & 473 \\
Rocket.Chat    & 31  \\
\bottomrule
\end{tabular}
\end{minipage}
\hfill
\begin{minipage}[t]{0.47\textwidth}
\centering
\caption{Number of training tasks used across training sources.}
\label{tab:train_data}
\small
\begin{tabular}{lc}
\toprule
\textbf{Training Source} & \textbf{Train Size} \\
\midrule
EnterpriseArena  & 1000 \\
EnterpriseBench  & 1000 \\
Frappe-HR        & 200  \\
Zammad           & 200  \\
Plane            & 100  \\
GitLab           & 100  \\
Rocket.Chat      & 200  \\
Dolibarr-CRM     & 200  \\
\bottomrule
\end{tabular}
\end{minipage}

\end{table}

\subsection{Extended Related Work}
\label{app:extended_related_work}
\textbf{Tool Learning.} Recent work has improved LLMs' ability to select and invoke predefined tools through prompting, demonstrations, and training \citep{qintoolllm, qian2023toolalpaca, liutoolace, schick2023toolformer}. Tool-based benchmarks have also evolved from API-centric settings such as ToolBench \citep{qintoolllm} and API-Bank \citep{li2023api} to richer interactive environments including WebArena \citep{zhouwebarena}, SWE-bench \citep{jimenezswe}, AgentCompany \citep{xu2024theagentcompany}, and TravelPlanner \citep{xie2024travelplanner}. However, these settings generally assume that the target environment and its tool interface are already available. In enterprise settings, the underlying workflows, state dependencies, and application-specific tool surface may instead be inaccessible; \name{} addresses this preceding problem by reconstructing them from available documentation into a structured and executable environment.\\
\textbf{Environment Synthesis.}
Recent work synthesizes executable environments to scale agent training, either through model-based simulation or programmatic generation \citep{wang2026agent,song2026envscaler}. While these approaches enable large-scale interaction, they primarily construct new environments from generated tasks, scenarios, or programmatic specifications rather than reproduce the behavior of a particular enterprise application. This distinction is important in enterprise settings, where workflows, access constraints, state transitions, and business rules are specific to the target system. In contrast, \name reconstructs these application dynamics from the target system's own documentation, organizes them into an SFG, and compiles the recovered database and API specifications into an executable environment for agent training and evaluation.
\\
\textbf{Enterprise Agent Environments.}
Evaluating agents on realistic business workflows has gained traction through domain-specific benchmarks such as CRMArena \citep{huang-etal-2025-crmarena, huang-etal-2026-crmarena-pro} and $\tau$-Bench \citep{yao2024tau}, as well as broader workplace environments including WorkArena \citep{drouin2024workarena}, AgentCompany \citep{xu2024theagentcompany}, and EnterpriseBench \citep{vishwakarma2025can}. More recent environments such as EnterpriseArena \citep{agarwal2026enterpriselab} and EnterpriseOps-Gym \citep{malay2026enterpriseops} provide executable, stateful enterprise applications for evaluating long-horizon tool use. However, these environments are manually constructed around predefined applications and dynamics, and therefore do not directly address how to reproduce a new target application's behavior when its implementation is inaccessible. In contrast, \name{} reconstructs application-specific workflows, APIs, database state, and their dependencies from the target system's available documentation, producing both structured environment knowledge and an executable emulation for agent training and evaluation.

\subsection{Baselines and Context Conditions.}
\label{app:baselines}
We use ReAct~\citep{yao2022react}, implemented with LangChain~\citep{LangChain_2024}, as the common agent harness across experiments. We evaluate GPT-5.1\footnotemark{}, Qwen3-8B, Arctic-AWM-8B\footnotemark{}~\citep{wang2026agent}, Qwen3-8B trained on EnterpriseBench (EB)~\citep{vishwakarma2025can}, and Qwen3-8B trained on \name{} using Agentic GRPO. Arctic-AWM-8B is an 8B model trained using environments synthesized by Agent World Model (AWM), representing training on general application environments. Training-set sizes for the trained models are reported in Table~\ref{tab:train_data}.

To study task-time knowledge separately from training, each model is evaluated under three context conditions: \emph{No Context}, \emph{+ Manual RAG}, and \emph{+ SFG RAG}. Both RAG settings use the same M3DocRAG retriever~\citep{cho2024m3docrag}; Manual RAG retrieves from the original enterprise documentation, while SFG RAG retrieves from the reconstructed SFG. Thus, the two conditions differ only in the knowledge source.

\subsection{Implementation Details}
\label{app:implementation}

\textbf{Environment Generation.}
We use GPT-5.1 with the \name \space pipeline at temperature 1.0 to generate executable simulations for the six applications from their respective documentation. The scale of the source documentation is reported in Table~\ref{tab:application_pages}. For \name{} training data, workflows captured in the SFG are used as task templates following the task-generation approaches of~\citep{vishwakarma2025can,agarwal2026enterpriselab} to construct executable tasks reflecting the reconstructed application dynamics.

\noindent\textbf{Training Configuration.}
We generate 1000 training tasks each for EnterpriseBench, \name{}, and EnterpriseArena, and train Qwen3-8B using Agentic GRPO on $4\times$H200 GPUs (140GB each). Agentic GRPO uses group size $G=4$ with four trajectories per task, learning rate $1\times10^{-5}$, \texttt{max\_output\_tokens}=512, \texttt{max\_context\_length}=16k, KL coefficient $\beta=0.001$, and temperature 1.0 during online training. Training takes approximately 24--30 hours.

\noindent\textbf{Inference Configuration.}
We use a maximum input context length of 128k tokens and a maximum output length of 8k tokens for all models. Generation uses temperature 0.7 and top-$p$ 0.95. Proprietary and open-source baselines, excluding trained models, use 2-shot prompting with manually created and verified task examples.

Models are evaluated using either a ReAct-based agentic pipeline or a native-prompt pipeline, depending on their inference interface. In the ReAct pipeline, models alternate between reasoning, issuing tool calls to the environment backend, receiving observations, and generating subsequent actions. This evaluation covers proprietary models, Arctic-AWM-8B, Qwen3-8B trained on EnterpriseBench using Agentic GRPO, and our \name{}-trained models.

% \subsection{Expert Study Details}
% \label{app:exp_study}

% To validate the realism of Emulated Environment outputs and environment specifications, we conducted an expert study with nine professionals across Software Engineering, Business Development, Sales, IT Security, Human Resources, and Finance (Table~\ref{tab:profession_data}). 

% \begin{table}[]
% \centering
% \small
% \caption{\textbf{Domain Expert Demographics:} Professional roles, gender, and age distribution of the nine domain experts who validated \name \space generated environment specifications.}
% \label{tab:profession_data}

% \begin{tabular}{p{0.62\columnwidth}cc}
% \toprule
% \textbf{Profession} & \textbf{Gender} & \textbf{Age} \\
% \midrule
% Software Engineer & M & 25 \\
% Senior Engineer & F & 29 \\
% \midrule
% Business Development Representative & F & 26 \\
% Sales Manager & F & 35 \\
% \midrule
% IT Engineer & M & 29 \\
% IT Security Head & M & 32 \\
% \midrule
% HR Head & F & 40 \\
% Lead HR & F & 30 \\
% \midrule
% Finance Manager & F & 36 \\
% \bottomrule
% \end{tabular}
% \end{table}

\subsection{Impact Statement}
\label{app:impact} 
\name{} can reduce dependence on direct access to live enterprise applications by reconstructing document-grounded executable environments that serve as proxies for agent training and evaluation. This can enable safer and less costly experimentation when repeated interaction with the target system is restricted or expensive. The fidelity of such proxies, however, is bounded by the functionality exposed in the available documentation and the accuracy of reconstruction; undocumented business rules, access constraints, or deployment-specific customizations may not be captured. Applying EES to proprietary enterprise artifacts may also expose sensitive workflows, schemas, or organizational policies, requiring appropriate access control and data-governance safeguards.

\subsection{Assets, Licenses, and Terms of Use}
\label{app:licenses}

Table~\ref{tab:opensource_licenses} lists all open-source models and 
software used in this work along with their licenses.
Table~\ref{tab:benchmarks_licenses} list EnterpriseArena and EnterpriseBench benchmark used in this work along with its licenses and usage. \\
Table~\ref{tab:proprietary_apis} lists proprietary models accessed 
via API. All assets were used in accordance with their respective 
licenses and terms of service.

\begin{table}[h]
\centering
\small
\caption{Licenses of models and software used in this work.}
\label{tab:opensource_licenses}
\begin{tabular}{lll}
\toprule
\textbf{Asset} & \textbf{Type} & \textbf{License} \\
\midrule
Qwen 3-8B & Base Model & Apache 2.0 \\
Arctic-AWM-8B & Trained Model & Apache 2.0 \\
GitLab CE & Enterprise App & MIT License \\
Frappe HR & Enterprise App & GNU GPL v3 \\
Zammad & Enterprise App & GNU AGPL v3 \\
RocketChat & Enterprise App & MIT License \\
Dolibarr & Enterprise App & GNU GPL v3 or later \\
Plane & Enterprise App & GNU AGPL v3 \\
\bottomrule
\end{tabular}
\end{table}

% \begin{table}[h]
% \centering
% \small
% \caption{Benchmarks used for evaluation in this work.}
% \label{tab:benchmarks_licenses}
% \begin{tabular}{llp{4cm}}
% \toprule
% \textbf{Benchmark} & \textbf{License} & \textbf{Usage in This Work} \\
% \midrule
% EnterpriseArena~\citep{agarwal2026enterpriselab} & MIT & 
%     Evaluation + Training \\
% \midrule
% EnterpriseBench~\citep{vishwakarma2025can} & MIT & 
%    Training \\
% \bottomrule
% \end{tabular}
% \end{table}

% \begin{table}[h]
% \centering
% \small
% \caption{Proprietary models accessed via API.}
% \label{tab:proprietary_apis}
% \begin{tabular}{lllp{3cm}}
% \toprule
% \textbf{Model} & \textbf{Provider} & \textbf{Access Via} & \textbf{Terms} \\
% \midrule

% GPT-5.1         & OpenAI        & Azure AI Foundry  & 
%     \href{https://openai.com/policies/usage-policies}{OpenAI Usage Policy} \\
% Claude-5-Sonnet & Anthropic   & AWS Bedrock       & 
%     \href{https://www.anthropic.com/legal/aup}{Anthropic Usage Policy} \\
% \bottomrule
% \end{tabular}
% \end{table}

\begin{table}[h]
\centering
\small

% ---------- Benchmark table ----------
\begin{minipage}{0.75\textwidth}
\centering
\caption{Benchmarks used for evaluation in this work.}
\label{tab:benchmarks_licenses}

\begin{tabularx}{\linewidth}{@{}l l X@{}}
\toprule
\textbf{Benchmark} & \textbf{License} & \textbf{Usage in This Work} \\
\midrule
EnterpriseArena~\citep{agarwal2026enterpriselab} & MIT & Evaluation + Training \\
EnterpriseBench~\citep{vishwakarma2025can} & MIT & Training \\
\bottomrule
\end{tabularx}
\end{minipage}

\vspace{0.4cm}

% ---------- Proprietary models table ----------
\begin{minipage}{0.9\textwidth}
\centering
\caption{Proprietary models accessed via API.}
\label{tab:proprietary_apis}

\begin{tabularx}{\linewidth}{@{}l l l X@{}}
\toprule
\textbf{Model} & \textbf{Provider} & \textbf{Access Via} & \textbf{Terms} \\
\midrule
GPT-5.1 &
OpenAI &
Azure AI Foundry &
\href{https://openai.com/policies/usage-policies}{OpenAI Usage Policy} \\

Claude-5-Sonnet &
Anthropic &
AWS Bedrock &
\href{https://www.anthropic.com/legal/aup}{Anthropic Usage Policy} \\
\bottomrule
\end{tabularx}
\end{minipage}

\end{table}
Proprietary models were accessed exclusively via commercial APIs for 
research evaluation, in compliance with each provider's usage policies. 
No proprietary model weights were accessed or redistributed, and 
generated outputs are used solely for benchmark evaluation purposes.

%%%%%%%%%%%%%%%%%%%%%%%%%%%%%%%%%%%%%%%%%%%%%%%%%%%%%%%%%%%%

\newpage
\clearpage
\section*{NeurIPS Paper Checklist}

\begin{enumerate}

\item {\bf Claims}
    \item[] Question: Do the main claims made in the abstract and introduction accurately reflect the paper's contributions and scope?
    \item[] Answer: \answerYes{} % Replace by \answerYes{}, \answerNo{}, or \answerNA{}.
    \item[] Justification: The abstract and introduction clearly state our key contributions: 1) Enterprise Emulation System(EES) - a framework that reconstructs enterprise application dynamics from documentations. 2) Fidelity of our reconstructed Environment, 3) Emperical results show Agent Improvement using EES output artifacts.

\item {\bf Limitations}
    \item[] Question: Does the paper discuss the limitations of the work performed by the authors?
    \item[] Answer: \answerYes{}{} % Replace by \answerYes{}, \answerNo{}, or \answerNA{}.
    \item[] Justification: The limitations section is included in the Appendix, where we explicitly discuss the scope of the proposed method, its assumptions, and scenarios where performance may be constrained.

\item {\bf Theory assumptions and proofs}
    \item[] Question: For each theoretical result, does the paper provide the full set of assumptions and a complete (and correct) proof?
    \item[] Answer: \answerNA{} % Replace by \answerYes{}, \answerNo{}, or \answerNA{}.
    \item[] Justification: No theoretical result. All empirical results.

    \item {\bf Experimental result reproducibility}
    \item[] Question: Does the paper fully disclose all the information needed to reproduce the main experimental results of the paper to the extent that it affects the main claims and/or conclusions of the paper (regardless of whether the code and data are provided or not)?
    \item[] Answer: \answerYes{} % Replace by \answerYes{}, \answerNo{}, or \answerNA{}.
    \item[] Justification: The detailed hyperparameter analysis and step by step process followed to
generate the results are detailed in the Appendix.

\item {\bf Open access to data and code}
    \item[] Question: Does the paper provide open access to the data and code, with sufficient instructions to faithfully reproduce the main experimental results, as described in supplemental material?
    \item[] Answer: \answerNo{} % Replace by \answerYes{}, \answerNo{}, or \answerNA{}.
    \item[] Justification: The source code and data are proprietary and cannot be open-sourced due to internal policy.

\item {\bf Experimental setting/details}
    \item[] Question: Does the paper specify all the training and test details (e.g., data splits, hyperparameters, how they were chosen, type of optimizer) necessary to understand the results?
    \item[] Answer: \answerYes{} % Replace by \answerYes{}, \answerNo{}, or \answerNA{}.
    \item[] Justification: All details are present in the Experimental Setup and Appendix.

\item {\bf Experiment statistical significance}
    \item[] Question: Does the paper report error bars suitably and correctly defined or other appropriate information about the statistical significance of the experiments?
    \item[] Answer: \answerNo{} % Replace by \answerYes{}, \answerNo{}, or \answerNA{}.
    \item[] Justification: The experimental tables report do not include error bars or confidence intervals. While estimating inference-time variability for proprietary models would require 
multiple high-cost API evaluations, the paper includes the experimental analysis of reproducibility across runs and reports the mean and standard deviation.

\item {\bf Experiments compute resources}
    \item[] Question: For each experiment, does the paper provide sufficient information on the computer resources (type of compute workers, memory, time of execution) needed to reproduce the experiments?
    \item[] Answer: \answerYes{} % Replace by \answerYes{}, \answerNo{}, or \answerNA{}.
    \item[] Justification: All details are present in the Implementation details and Additional Details of the Appendix
    
\item {\bf Code of ethics}
    \item[] Question: Does the research conducted in the paper conform, in every respect, with the NeurIPS Code of Ethics \url{https://neurips.cc/public/EthicsGuidelines}?
    \item[] Answer: \answerYes{} % Replace by \answerYes{}, \answerNo{}, or \answerNA{}.
    \item[] Justification: Experimentation is mostly performed on open benchmark datasets

\item {\bf Broader impacts}
    \item[] Question: Does the paper discuss both potential positive societal impacts and negative societal impacts of the work performed?
    \item[] Answer: \answerYes{} % Replace by \answerYes{}, \answerNo{}, or \answerNA{}.
    \item[] Justification: The Impact Statement is present in the Appendix.
    
\item {\bf Safeguards}
    \item[] Question: Does the paper describe safeguards that have been put in place for responsible release of data or models that have a high risk for misuse (e.g., pre-trained language models, image generators, or scraped datasets)?
    \item[] Answer: \answerNA{} % Replace by \answerYes{}, \answerNo{}, or \answerNA{}.
    \item[] Justification: This paper does not have such risks. As, the dataset used for training and evaluation are open source and published works.

\item {\bf Licenses for existing assets}
    \item[] Question: Are the creators or original owners of assets (e.g., code, data, models), used in the paper, properly credited and are the license and terms of use explicitly mentioned and properly respected?
    \item[] Answer: \answerYes{} % Replace by \answerYes{}, \answerNo{}, or \answerNA{}.
    \item[] Justification: Licenses for all open-source software and terms for proprietary APIs are detailed in Appendix~\ref{app:licenses}. Benchmarks (EnterpriseBench and EnterpriseArena) are used under their respective licenses.

\item {\bf New assets}
    \item[] Question: Are new assets introduced in the paper well documented and is the documentation provided alongside the assets?
    \item[] Answer: \answerNA{} % Replace by \answerYes{}, \answerNo{}, or \answerNA{}.
    \item[] Justification: Due to internal policy constrains, we are currently not releasing the code and respective documentation.

\item {\bf Crowdsourcing and research with human subjects}
    \item[] Question: For crowdsourcing experiments and research with human subjects, does the paper include the full text of instructions given to participants and screenshots, if applicable, as well as details about compensation (if any)? 
    \item[] Answer: \answerYes{} % Replace by \answerYes{}, \answerNo{}, or \answerNA{}.
    \item[] Justification: We conduct a human evaluation in which domain experts assess the fidelity of the generated environment specifications. Details of the expert evaluation and participants are provided in Appendix~A.8.

\item {\bf Institutional review board (IRB) approvals or equivalent for research with human subjects}
    \item[] Question: Does the paper describe potential risks incurred by study participants, whether such risks were disclosed to the subjects, and whether Institutional Review Board (IRB) approvals (or an equivalent approval/review based on the requirements of your country or institution) were obtained?
    \item[] Answer: \answerNA{} % Replace by \answerYes{}, \answerNo{}, or \answerNA{}.
    \item[] Justification: The human evaluation consists of domain experts assessing system-generated artifacts and does not constitute human-subject research requiring IRB or equivalent approval under the applicable institutional requirements.

\item {\bf Declaration of LLM usage}
    \item[] Question: Does the paper describe the usage of LLMs if it is an important, original, or non-standard component of the core methods in this research? Note that if the LLM is used only for writing, editing, or formatting purposes and does \emph{not} impact the core methodology, scientific rigor, or originality of the research, declaration is not required.
    %this research? 
    \item[] Answer: \answerYes{} % Replace by \answerYes{}, \answerNo{}, or \answerNA{}.
    \item[] Justification: The research uses LLMs during generating the Emulated Systems, training , and other experiments which are explicitly mentioned in the paper.

\end{enumerate}

\end{document}